\documentclass{article}

\usepackage[dblblindworkshop,final]{neurips_2026}
\makeatletter
\workshoptitle{AI for Drug Discovery -- Bridging the Translation Gap (AI4DD), and Generative and Experimental Perspectives for Biomolecular Design (GEM)}

\providecommand{\venueheader}{}          
\usepackage{verbatim}                    
\makeatletter
\@ifundefined{ack}{%
  \newenvironment{ack}{\subsubsection*{Acknowledgments}}{}%
  \AtBeginDocument{\ificlrfinal\else\fi}%
}{}
\makeatother

\usepackage[utf8]{inputenc}
\usepackage[T1]{fontenc}
\usepackage{hyperref}
\usepackage{url}
\usepackage{booktabs}
\usepackage{amsfonts}
\usepackage{amsmath}
\usepackage{nicefrac}
\usepackage{microtype}
\usepackage{graphicx}
\usepackage{multirow}
\usepackage{array}
\usepackage{subcaption}
\usepackage{placeins}
\usepackage{pdflscape}

\title{Permuted Evolutionary Tuning Improves Protein Language Modeling for Variant Effect Prediction}

\author{%
  Saar Shoer\thanks{Correspondence: \texttt{ss7930@cumc.columbia.edu}} \\
  Department of Systems Biology \\
  Columbia University Irving Medical Center \\
  New York, NY, USA \\
  \And
  Etowah Adams \\
  Department of Systems Biology \\
  Columbia University Irving Medical Center \\
  New York, NY, USA \\
  \AND
  Robert Steele \\
  Department of Neurosurgery \\
  NYU Langone Health \\
  \makebox[\affilw][c]{New York, NY, USA} \\
  \And
  Mohammed AlQuraishi \\
  Department of Systems Biology \\
  Columbia University Irving Medical Center \\
  New York, NY, USA \\
}
\newlength{\affilw}
\AtBeginDocument{\settowidth{\affilw}{Columbia University Irving Medical Center}}
\begin{document}

\maketitle
\venueheader

\begin{abstract}
Understanding and predicting protein fitness is central to basic biology and protein
design. In nature, protein fitness landscapes are probed by random mutations, genetic drift,
and selection. Experimentally, deep mutational scanning maps local
fitness landscapes under controlled conditions. Protein language models provide a
computational route for estimating hidden regions of these landscapes. Masked-token
objectives are well suited for modeling amino acid substitutions, whereas insertions
and deletions are challenging to represent as they alter sequence length. We
show that continued training of a protein language model with a new permuted homologous
sequence-to-sequence denoising objective substantially improves zero-shot variant
effect prediction on the ProteinGym benchmarks relative to baseline ProtT5. For substitutions, the Spearman correlation increased from 0.397 to 0.432, surpassing the strongest single-sequence model, ESM2 at 0.414. Gains were even more pronounced for indels, increasing from 0.215 to 0.491, falling short of the best predictor, PoET at 0.517, while outperforming it in 7 out of 11 subcategories.
\end{abstract}

\vspace{-10pt}

\begin{figure}[h]
  \centering 
  \includegraphics[width=0.7\linewidth]{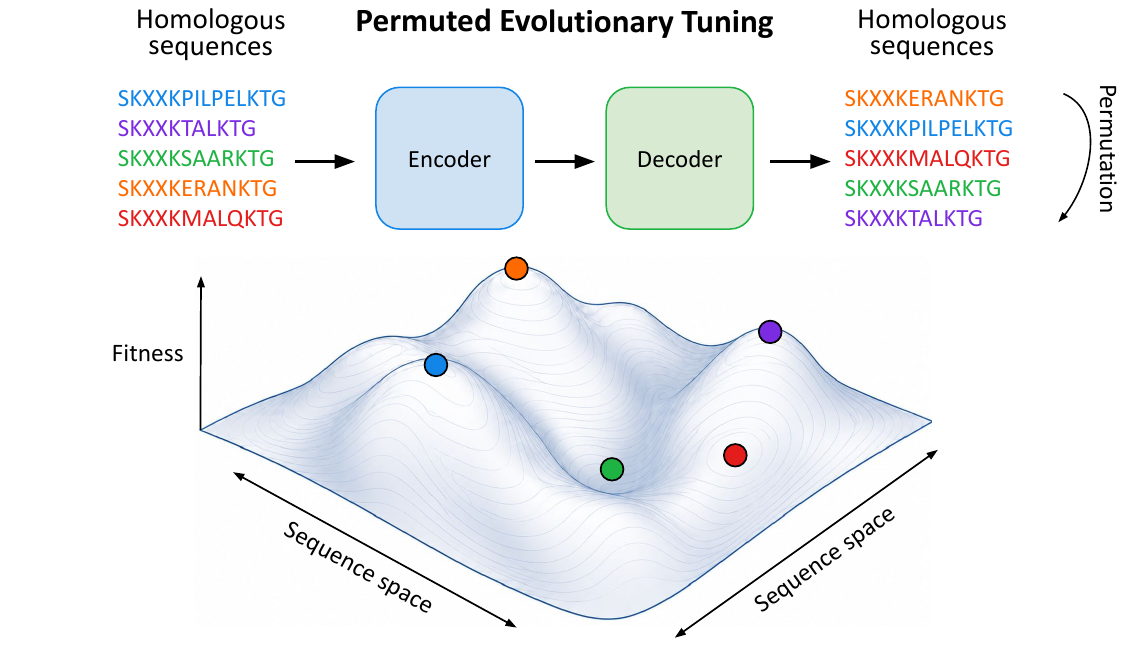}
  \caption{PET --- Permuted Evolutionary Tuning method illustration.}
  \label{fig:pet}
\end{figure}

\section{Introduction}

Predicting the effect of sequence variations on protein function is fundamental to
biological understanding and protein engineering, yet protein fitness landscapes remain
only partly sampled. Natural variation gives an incomplete, functionally favoring view of the sequence space, whereas deep mutational scanning (DMS) can measure variant
effects exhaustively but is limited in scope and heavily dependent on assay context
\citep{fowler2014deep}.

Protein language models (pLMs) have emerged as a useful complementary approach for variant effect prediction (VEP)
\citep{rives2021biological, meier2021language}. Trained on large
unlabeled protein corpora, these models capture broad biochemical and evolutionary
principles solely from sequence patterns \citep{adams2025mechanistic,simon2025interplm}. Global
pretraining alone, however, does not reliably capture protein-specific fitness landscapes.

In practice, pLMs' performance is often enhanced by incorporating
additional modalities such as structure or multiple sequence alignment (MSA). MSA can be
computationally expensive to construct, biased toward the query sequence, and introduces
sequence artifacts such as gap placement \citep{rao2021msa, notin2022trancepteve}. An
alternative alignment-free strategy, evolutionary tuning, finetunes a pretrained pLM on
family-specific homologous sequences \citep{alley2019unified}. Variations of this
homologous adaptation remain effective even on strong pre-trained models such as ESM2 \citep{lin2023evolutionary}, and have
been shown to improve VEP for substitutions
\citep{gordon2024protein, koehl2026deep}. Encoder-only models such as ESM2, however, cannot naturally represent indels.

We hypothesized that MSA signal and evolutionary tuning could be unified by training pLMs
to learn homologous sequence conservation implicitly, without alignment, improving
the modeling of protein fitness and consequently VEP. We
formulated this as a sequence-to-sequence denoising task in which a model is tuned to
a specific protein family by translating one natural homolog into another, rather than
reconstructing random noise. Because homologs differ in length and indels require a
length-flexible framework, we adopted a pretrained encoder-decoder baseline.

\section{Methods}

\paragraph{Model selection.}
We surveyed pretrained encoder-decoder pLMs trained solely on protein sequence information using a
 comprehensive review of the field \citep{wang2025comprehensive}. This review pointed to ProtT5 and
Ankh as candidates \citep{elnaggar2022prottrans, elnaggar2023ankh}. We evaluated the best reported version
of each on zero-shot VEP as described below.
ProtT5-XL-UniRef50 outperformed Ankh-large (Table~\ref{tab:benchmark}). Thus, we focused
on ProtT5 but also report the main findings on Ankh.

\paragraph{Model initialization and tuning.}
We adapted the globally pre-trained models to each target protein family using parameter-efficient continued
training (PEFT) with low-rank adaptation (LoRA) applied to the attention projection matrices
($q$, $k$, $v$, and $o$; rank~$=4$, scaling factor~$=1$) \citep{hu2022lora}. Continued training was
performed with the AdamW optimizer using default parameters ($\beta_1=0.9$,
$\beta_2=0.999$, $\varepsilon=1\times10^{-8}$, weight decay~$=0$, maximum gradient
norm~$=1$), a learning rate of $3\times10^{-4}$, a cosine learning-rate schedule, and no
warm-up. FP16 was used for mixed-precision training in ProtT5 but not in Ankh, as Ankh
does not support it. Tuning was executed on a single NVIDIA A6000 GPU with 48GB. This
setup followed ProtT5 and Ankh's continued-training recommendations \citep{schmirler2024fine} without further optimization in this study.

\paragraph{Homologous sequence retrieval.}
For each protein, the wild-type query sequence was taken from ProteinGym
\citep{notin2023proteingym}. Homologs were obtained using ColabFold
MMseqs2 API on August 16, 2026, with environmental sequences enabled
\citep{mirdita2022colabfold}. The training set consisted of the wild-type together with de-duplicated retrieved homologs. Retrieval through the API took 15.7 minutes and
yielded 8,191 sequences per protein (medians; range 26--26,253). Larger, more diverse homolog sets resulted in improved log-likelihood scores (Figure~\ref{fig:confounding}).

\paragraph{Sequence pre-processing.}
Sequences were uppercased and rare or ambiguous amino acids (O, B, U, Z, J) replaced with
X. Residues were tokenized with spaces between amino acids for ProtT5 and without for
Ankh. Maximum sequence length was set by the wild-type: 256 residues
for proteins of length $\leq 256$, 512 for 257--512, and 1,024 otherwise. Per-device batch size was 2 and gradient
accumulation 4, resulting in an effective batch size of 8 as recommended by
\citet{schmirler2024fine}.

\paragraph{Permuted evolutionary tuning.}
The main continued-training objective was homolog-to-homolog sequence
translation without masking. Within each mini-batch, source-target pairs were
formed by a random permutation, such that each input sequence was assigned an output
sequence from a different homolog. A new random
permutation was drawn at each epoch. Decoder inputs were generated by right-shifting the target
tokens in standard T5 fashion \citep{raffel2020exploring}. This objective forced the
model to learn sequence relationships between homologs  while naturally
accommodating indels. During permuted tuning, incomplete final mini-batches were
dropped.

\paragraph{Checkpoint selection.}
While tuning for up to 600 global steps, we monitored masked-token reconstruction
perplexity on the training homologs and, as validation, on ProteinGym wild-type sequences
from other proteins. Around global step 500 we observed a drop in homolog
perplexity alongside a rise on other proteins, suggesting overfitting to family-specific
patterns at the cost of generalizability. We therefore selected step-400 checkpoints for downstream analyses in all proteins, with no exposure to the DMS labels. For a
300-residue protein such as \textit{Escherichia coli} $\beta$-lactamase, this constitutes $10^{16}$ FLOPs.

\paragraph{Masked language modeling evolutionary tuning.}
For comparison, we continued training baseline ProtT5 with a masked-token objective 
on the same sequences and the same number of
global steps as in the permuted tuning. In this setting, 15\% of non-special
residues were selected for masking, all selected positions were replaced with a sentinel
token, and the original residues served as decoder targets. A full-loss masking variant matching the per-step predicted-token count of permuted tuning
performed nearly identically to the sparse-loss version, so only the latter is reported. 

\paragraph{Deep mutational scanning.}
We used ProteinGym v1.3 DMS benchmarks, specifically designed for protein fitness evaluation \citep{notin2023proteingym}. These
comprise 217 substitution and 66 indel assays across 188 proteins. When the full
sequence exceeded the maximum model context window (occur only in substitutions), each variant was scored within a window centered on the average position
of its mutations. Overlap between retrieved homologs and tested variants was minimal
($<$3\%) and did not have a marked effect on the results (Figure~\ref{fig:confounding}). Following the ProteinGym aggregation protocol, we report Spearman correlations between model scores and DMS measurements per assay, averaged by UniProt ID, then averaged across assay types, so that each contributes equally.

\paragraph{Zero-shot variant effect prediction.}
Substitutions were scored using masked marginals relative to the wild-type: each position
was replaced by the sentinel token, log-probabilities over the vocabulary were
obtained, and scores summed across positions in the rare case of multiple substitutions, following standard convention
\citep{meier2021language}. The sentinel logit was read from the decoder output aligned to the
masked position in ProtT5, whereas in Ankh the decoder was given the start and sentinel
tokens and the logit read from the final position. Masked marginals are only
defined for substitutions; indels were therefore scored by teacher-forced decoding without masking,
conditioning the encoder on the wild-type and taking the average
log-likelihood across non-padding positions. Both scores reflect how likely the model is to generate a
variant given the wild-type context per residue. For comparison, substitutions were also scored by teacher forcing. Across scoring methods and mutant types, proteins with lower initial and higher final scores showed greater gains (Figure~\ref{fig:confounding}).

\section{Experiments}

\subsection{PET improves zero-shot variant effect prediction}

We first asked whether permuted evolutionary tuning (PET) improves zero-shot VEP relative to untuned baselines (Figure~\ref{fig:pet}). To this end, we used ProteinGym DMS benchmarks spanning diverse assay types, evolutionary depths, and taxonomic origins \citep{notin2023proteingym}.

Across mutation types, PET at 400 global steps consistently outperformed the
baselines, indicating a general benefit for zero-shot fitness prediction (Table~\ref{tab:benchmark}). PET performance
improved over ProtT5 from an average Spearman correlation of 0.397 to 0.432 for substitutions and
0.215 to 0.491 for indels. Over Ankh, PET improved from
0.378 to 0.400 for substitutions and from 0.021 to only 0.075 for indels. Given
that ProtT5 indels start at 0.215 and Ankh at 0.021, PET appears to amplify signal present in
the pretrained baseline rather than create it. Ankh has also been
reported to respond less favorably to fine-tuning than ProtT5 and ESM2 across eight tasks
\citep{schmirler2024fine}.

PET improved performance across all assay types (Table~\ref{tab:strat}). Indel gains
over ProtT5 ranged from $\Delta r=0.134$ on stability to 0.373 on activity,
with organismal fitness (0.294) and expression (0.302) in between. For substitutions,
the largest gains were on binding (0.064) and activity (0.055), with
smaller but consistent gains on organismal fitness (0.027), stability (0.016), and
expression (0.014). Notably, the asymmetry between mutation types was most extreme for
expression, where PET improved indel prediction 22-fold more than substitution
prediction, roughly twice the ratio of any other assay type. Expression may therefore
depend on properties, such as length, altered by indels but not substitutions. The relationship between expression level and sequence length has been reported across but not within proteins 
\citep{chiaromonte2003gene, grishkevich2014gene}. The PET
 assay-type pattern differs from an evolutionary-transition tuning paradigm
across proteins, whose substitution gains over ESM2-150M concentrate in
organismal fitness and are minimal for stability and binding
\citep{koehl2026deep}. The authors note that growth rate is a holistic proxy for
general proteome constraints, which a single model trained across many families is well
positioned to capture. By contrast, PET shows that tuning per protein family favors phenotypes that more
directly reflect specific functional constraints.

The benefit of PET grew with mutational depth (Table~\ref{tab:strat}). Relative to
ProtT5, PET performance improved by $\Delta r=0.025$ for single
substitutions, and increased monotonically to 0.140 for variants with five or more
substitutions. Because variants with multiple substitutions are scored by masked marginals computed independently per position and then summed, this scheme
cannot represent epistasis; the widening gap therefore reflects better-calibrated
per-position distributions, whose benefit compounds upon summation.
Notably, degradation of performance with mutational depth is characteristic of
single-sequence models: ESM2-650M declines from 0.422 to 0.163 between
depth 1 and 4 \citep{notin2023proteingym}, as does ProtT5 from 0.401 to 0.171. PET declines only from
0.426 to 0.287, even reaching 0.352 at depth 5+ (Figure~\ref{fig:baselines}).

\subsection{PET yields competitive zero-shot performance}

\begin{table}[t]
  \caption{\textbf{Benchmark performance} (Spearman $r$). Top-ranked ProteinGym leaderboard
  model per benchmark (bold) and data modality (underlined), plus ablation analysis. Values in
  parentheses are bootstrap standard errors (10,000 resamples) of the paired difference from ProtT5-PET.}
  \label{tab:benchmark}
  \centering
  \footnotesize
  \setlength{\tabcolsep}{5pt}
  \renewcommand{\arraystretch}{0.92}
  \begin{tabular}{llcc}
    \toprule
    Richest data modality & Model & Substitutions & Indels \\
    \midrule
    \multirow{4}{*}{Homologs} & PoET       & 0.470 (0.007) & \textbf{0.517} (0.024) \\
                              & Protriever & \underline{0.479} (0.008) & --- \\
                              & Ankh-PET (ours)   & 0.400 (0.009) & 0.075 (0.032) \\
                              & ProtT5-PET (ours) & 0.432 (0.000) & 0.491 (0.000) \\
    \midrule
    \multirow{2}{*}{Ablation} & ProtT5-MLM & 0.415 (0.006) & 0.212 (0.025) \\
                                       & PET only & 0.087 (0.014) & 0.024 (0.025) \\
    \midrule
    \multirow{4}{*}{Single sequence} & ProtT5  & 0.397 (0.008) & 0.215 (0.026) \\
                                     & Ankh    & 0.378 (0.009) & 0.021 (0.031) \\
                                     & ESM2    & \underline{0.414} (0.009) & --- \\
                                     & Progen2 & 0.380 (0.010) & \underline{0.465} (0.036) \\
    \midrule
    \multirow{2}{*}{MSA} & VespaG      & \underline{0.458} (0.007) & --- \\
                         & TranceptEVE & 0.455 (0.008) & \underline{0.424} (0.027) \\
    \midrule
    Structure & AIDO Protein-RAG & \textbf{0.518} (0.009) & --- \\
    \bottomrule
  \end{tabular}
\end{table}

We next compared ProtT5-PET with contemporary zero-shot predictors. On substitutions, PET, at a one-time cost of family tuning,  outperformed the best single-sequence model, ESM2-650M (0.432 vs. 0.414)
\citep{lin2023evolutionary} (Table~\ref{tab:benchmark}), overall and in 8 of 12 subcategories (Figure~\ref{fig:baselines}). Nonetheless, PET remained below predictors that use more than a single sequence: the best
homology-based model, Protriever at 0.479 \citep{weitzman2025protriever}, which, unlike PET, retrieves and conditions on multiple homologs at inference; the best MSA-derived model, VespaG at
0.458 \citep{marquet2024expert}, which distills GEMME scores \citep{laine2019gemme}, and
the best structure-incorporating model, AIDO Protein-RAG at 0.518
\citep{sun2024mixture}.

In contrast, on indels, ProtT5-PET was competitive with the best predictor, PoET
(0.491 vs.\ 0.517) \citep{truong2023poet} (Table~\ref{tab:benchmark}), outperforming it in
7 of 11 subcategories (Figure~\ref{fig:baselines}). PET also scored higher than the
best single-sequence model, Progen2 at 0.465 \citep{nijkamp2023progen2}, and the best
MSA-derived model, TranceptEVE at 0.424 \citep{notin2022trancepteve}.

Both PET and PoET retrieve homologs with the ColabFold protocol, but apply it at
different stages. PoET is trained on homolog sets across proteins and, like Protriever, conditions on 15
subsamples of the family-retrieved sequences at inference and scores each variant in both sequence directions. PET is tuned from a baseline trained on
single sequences, internalizes homology during family tuning, and scores each variant in a single direction, conditioning only on the wild-type. Thus, relative to Protriever and PoET, PET trades per-family tuning cost for cheaper inference. 

The advantage of ProtT5-PET was most pronounced under limited evolutionary information; its margin over PoET on indels ($\Delta r=0.017$, 0.021, and 0.084 at high, medium, and low MSA depth) and over ESM2 on substitutions ($-0.030$, 0.037, and 0.069) grew as sequence depth decreased (Figure~\ref{fig:baselines}). PET also exceeded PoET in all taxa except viruses, the least common taxon in the benchmark ($-0.046$; $n=6$ viral indel proteins vs.\ 14--24 for other taxa), where PET nonetheless showed its largest margin over ESM2 (0.169; $n=28$ viral substitution proteins vs.\ 34--81 for other taxa). Conversely, across assay types, PET exceeded PoET only on indel stability, but that is the most common assay type (0.036; $n=55$ vs.\ $\leq 5$); stability was also the only assay type where ESM2 outperformed PET on substitutions ($-0.026$; $n=66$ vs.\ 12--64). This pattern explains PoET's higher overall correlation, since ProteinGym equally weighs assay types, regardless of protein count, taxa, or MSA depth. PET is therefore particularly well suited for VEP in sparse-homology regimes.

\subsection{PET sharpens pretrained model signals}

To determine which elements drive the observed gains, we compared ProtT5-PET with three
controls: baseline ProtT5; masked language modeling evolutionary tuning of ProtT5 without permutation (MLM evotuning); and PET from random initialization. ProtT5-PET
outperformed all three.

Relative to baseline ProtT5, ProtT5-PET improved performance by $\Delta r=0.035$ for
substitutions and 0.276 for indels (Table~\ref{tab:benchmark}), showing that PET
benefits both mutation types but yields far larger gains for indels, presumably because
of the length-flexible training regime. ProtT5-PET's substitution gain is
comparable to the 0.039 reported for evolutionary-transition tuning across proteins over ESM2-150M, a
baseline of similar strength (0.400) \citep{koehl2026deep}. This gain is larger than the reported 0.024
from family-specific MLM evotuning over ESM2-650M at 0.419 \citep{gordon2024protein} and the PET
0.022 gain over Ankh at 0.378. Comparison with MLM evotuning over the same baseline separates the
contribution of the permutation objective from that of tuning to the data. ProtT5-MLM evotuning
recovered roughly half of the substitution gain (0.018) but was worse
for indels ($-0.003$), leaving PET ahead by 0.017 and 0.279, respectively.
The permuted denoising objective is therefore more effective than masked-token continued
learning on the same data, and accounts for essentially the entire indel improvement. \textit{E. coli} $\beta$-lactamase stood out, improving substantially under PET for both
mutant types but hardly under MLM evotuning. It also highlighted improved per-position perplexity alignment with the DMS as a distinctive contribution of PET across proteins (Figures~\ref{fig:ablations_assay_type}--\ref{fig:perplexity_assay_type}).
Finally, PET from random initialization performed far worse than from pretrained ProtT5,
$-0.345$ for substitutions and $-0.467$ for indels, indicating that global pretraining is
necessary for strong downstream performance under our compute budget. This finding also echoes the Ankh observation of starting near chance and gaining little from PET on indels. PET therefore seems to enhance a pre-existing signal rather than establishing it from scratch.
Together, these ablations identify pretrained representations and the permuted tuning objective as the central ingredients of ProtT5-PET success.

\section{Conclusion}

We introduce permuted evolutionary tuning, a simple alignment-free sequence-augmentation strategy
 for adapting protein language models to family-specific variations
through homolog-to-homolog translation. Using the generative model ProtT5, we
show that PET improves zero-shot variant effect prediction over the baseline,
especially for indels. Ablations suggest these
gains require both global pretraining and the permuted denoising objective,
indicating that PET benefits from combining broad sequence priors with
family-specific information and a length-flexible training regime.

Together, our results show that sequence-only protein language models can capture
fitness-relevant information, and that objective-informed design is critical for
unlocking this knowledge. Adaptation is both a limitation and a strength of our
framework: it requires additional data retrieval and model tuning, but offers a
modular way to tailor a pre-trained baseline to the specific scientific
question at hand. Future work may evaluate PET's potential benefit for tasks beyond VEP.

\newpage
\begin{ack}
S.S. is supported by the Russell Berrie and Kalaniyot Foundations as well as the Israeli Council for Higher
Education (CHE) via postdoctoral fellowships. E.A. is supported by NIH T32 training grant
(no. 1T32GM158494-01). We thank Aravinda Chakravarti and the laboratories of
Nadav Brandes and Eric Oermann, for providing resources and engaging in discussions
during the early stages of this study. We particularly wish to thank Fiona McBride,
Anushka Sinha, and Ben Levy for their contributions.
\end{ack}

\section*{Code Availability}
The code used to conduct this study is available at
\url{https://github.com/saarshoer/PET}.

\newpage
\bibliographystyle{plainnat}
\bibliography{refs}

\newpage
\appendix
\setcounter{table}{0}
\renewcommand{\thetable}{S\arabic{table}}
\setcounter{figure}{0}
\renewcommand{\thefigure}{S\arabic{figure}}

\section{Supplementary}

\begin{table}[h]
  \caption{\textbf{Stratified benchmark performance} (Spearman $r$).}
  \label{tab:strat}
  \centering
  \small
  \setlength{\tabcolsep}{4pt}
  \begin{tabular}{llccccccc}
    \toprule
    & & \multicolumn{3}{c}{Substitutions} & & \multicolumn{3}{c}{Indels} \\
    \cmidrule(lr){3-5}\cmidrule(lr){7-9}
Category & Strata & ProtT5 & ProtT5-PET & $\Delta r$ & & ProtT5 & ProtT5-PET & $\Delta r$ \\
    \midrule
    \multirow{3}{*}{MSA depth} & Low & 0.345 & 0.407 & 0.062 & & 0.287 & 0.367 & 0.080 \\
     & Medium & 0.421 & 0.446 & 0.025 & & 0.400 & 0.524 & 0.124 \\
     & High & 0.467 & 0.483 & 0.016 & & 0.336 & 0.533 & 0.197 \\
    \midrule
    \multirow{5}{*}{Assay type} & Activity & 0.405 & 0.460 & 0.055 & & 0.145 & 0.518 & 0.373 \\
     & Binding & 0.290 & 0.354 & 0.064 & & --- & --- & --- \\
     & Expression & 0.411 & 0.425 & 0.014 & & 0.146 & 0.448 & 0.302 \\
     & Organismal fitness & 0.397 & 0.424 & 0.027 & & 0.175 & 0.469 & 0.294 \\
     & Stability & 0.481 & 0.497 & 0.016 & & 0.395 & 0.529 & 0.134 \\
    \midrule
    \multirow{4}{*}{Taxon} & Human & 0.429 & 0.453 & 0.024 & & 0.335 & 0.520 & 0.185 \\
     & Other Eukaryote & 0.445 & 0.501 & 0.056 & & 0.359 & 0.542 & 0.183 \\
     & Prokaryote & 0.435 & 0.432 & $-0.003$ & & 0.388 & 0.496 & 0.108 \\
     & Virus & 0.373 & 0.430 & 0.057 & & 0.428 & 0.515 & 0.087 \\
    \midrule
    \multirow{5}{*}{Mutation depth} & 1 & 0.401 & 0.426 & 0.025 & & --- & --- & --- \\
     & 2 & 0.202 & 0.259 & 0.057 & & --- & --- & --- \\
     & 3 & 0.210 & 0.304 & 0.094 & & --- & --- & --- \\
     & 4 & 0.171 & 0.287 & 0.116 & & --- & --- & --- \\
     & 5+ & 0.212 & 0.352 & 0.140 & & --- & --- & --- \\
    \bottomrule
  \end{tabular}
\end{table}

\clearpage

\makeatletter
\setlength{\@fptop}{0pt}
\setlength{\@fpsep}{12pt}
\setlength{\@fpbot}{0pt plus 1fil}
\makeatother
\newlength{\figw}\newlength{\figX}
\setlength{\figX}{6.4in}
\newcommand{\supfig}[4]{%
  \setlength{\figw}{\dimexpr\figX*1000/(#2-#1)\relax}%
  \makebox[\linewidth][l]{\hspace*{-\dimexpr\figw*#1/1000\relax}\includegraphics[width=\figw,trim=#3,clip]{#4}}}
\captionsetup[figure]{skip=18pt}
\captionsetup[subfigure]{font=bf,skip=14pt,labelformat=simple}
\renewcommand{\thesubfigure}{\Alph{subfigure}}
\begin{figure}[t]
  \centering
  \begin{subfigure}{\linewidth}
    \centering
    \supfig{131}{987}{4.8 5.2 6.0 32.0}{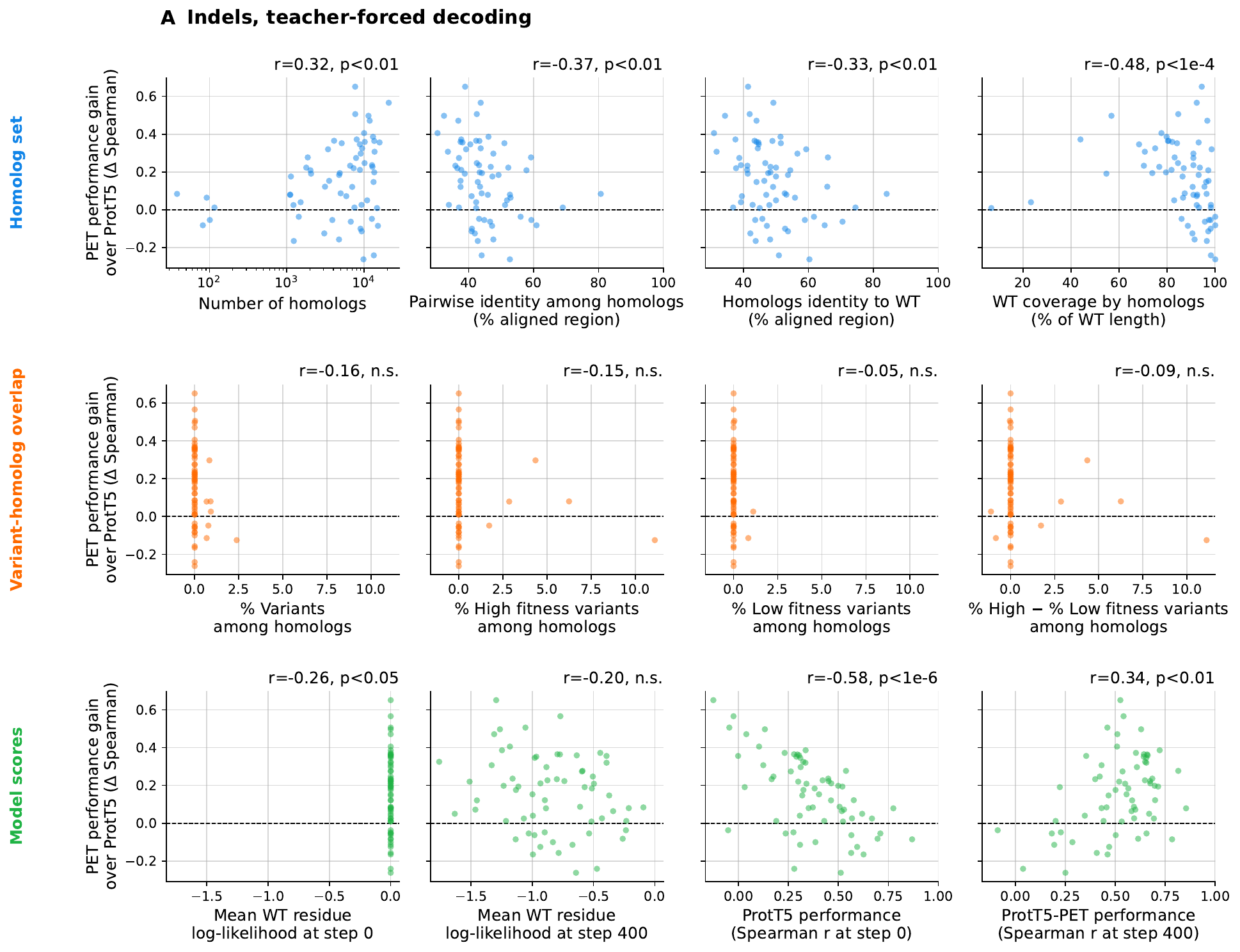}
    \caption{Indels, teacher-forced decoding}
  \end{subfigure}
  \caption{\textbf{Confounding analysis of ProtT5-PET performance gains.} Each point is a protein's performance change from baseline ProtT5 (step 0) to ProtT5-PET (step 400) in $\Delta$ Spearman correlation units ($y$-axis) plotted against a potential confounder ($x$-axis). Rows show homolog-set properties (top, blue), variant-homolog overlap (middle, orange), and model scores (bottom, green). High- and low-fitness variants are set by ProteinGym. Above each plot is the Spearman correlation between the $x$ and $y$ variables along with the $p$-value (n.s. = not significant). Log-likelihood scores at step 0 are near zero because the untuned model can reconstruct the wild-type (WT) by copying it.}
  \label{fig:confounding}
\end{figure}

\begin{figure}[t]\ContinuedFloat
  \centering
  \begin{subfigure}{\linewidth}
    \centering
    \supfig{128}{986}{4.8 5.2 5.0 32.0}{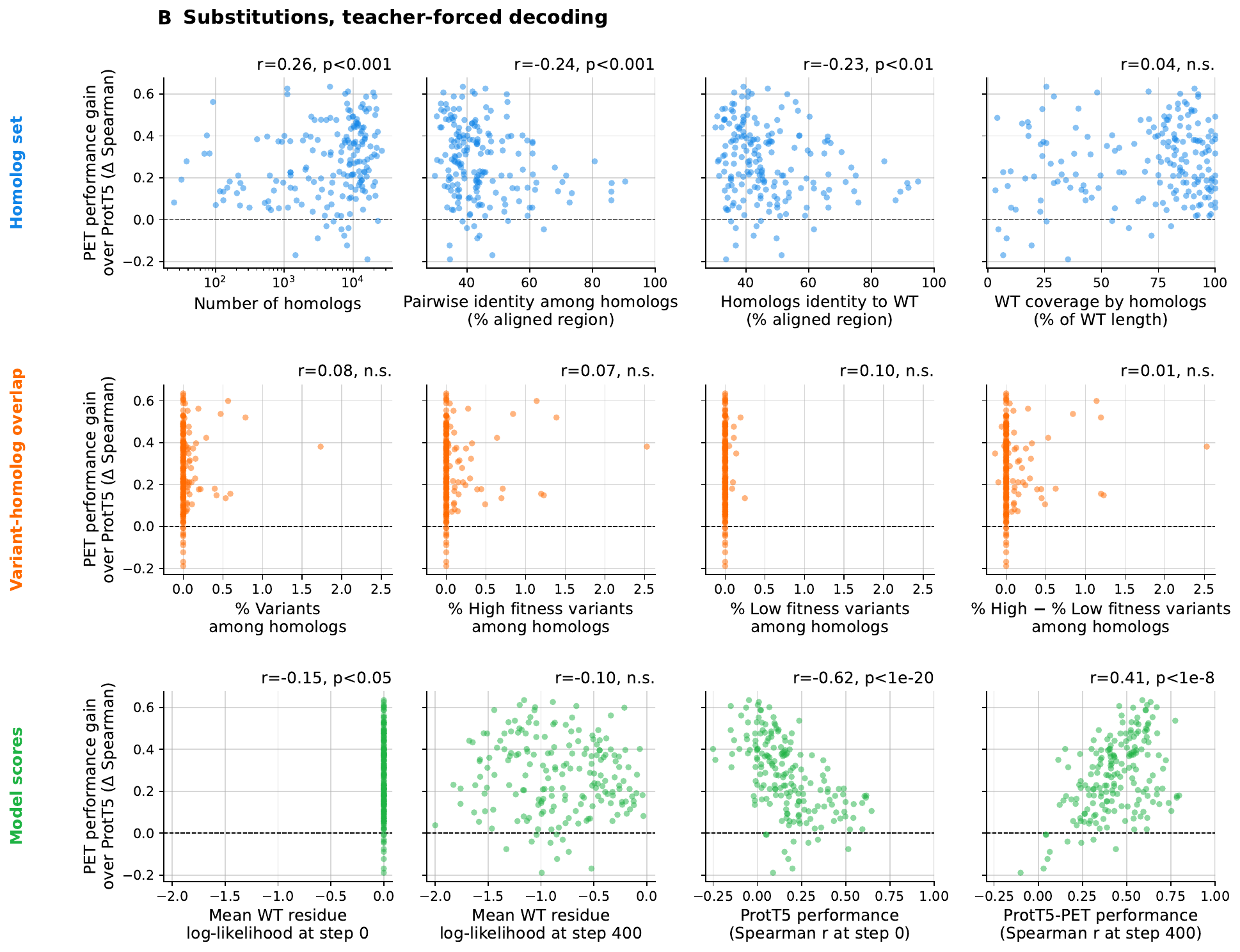}
    \caption{Substitutions, teacher-forced decoding}
  \end{subfigure}
\end{figure}

\begin{figure}[t]\ContinuedFloat
  \centering
  \begin{subfigure}{\linewidth}
    \centering
    \supfig{131}{987}{4.8 5.2 6.0 32.0}{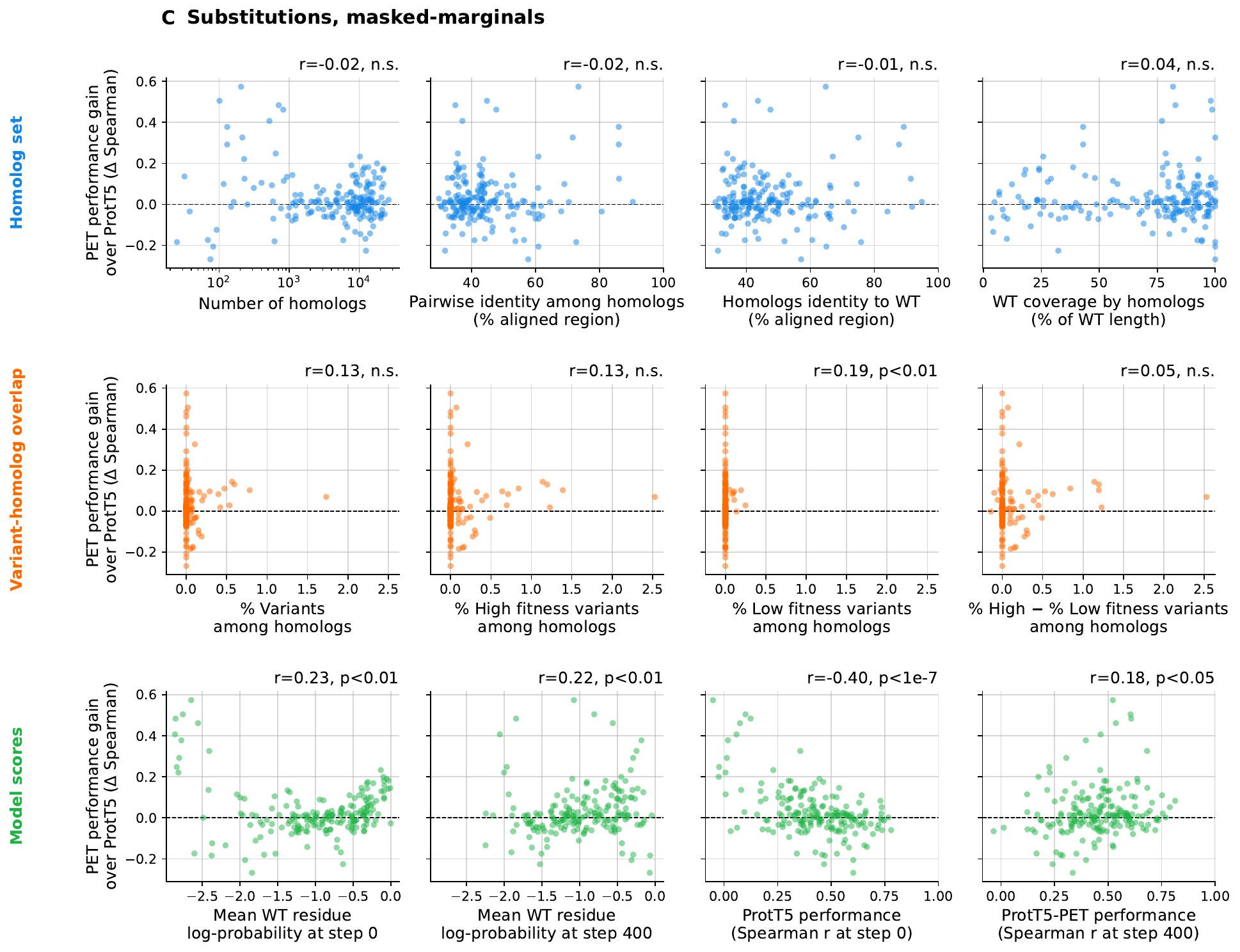}
    \caption{Substitutions, masked marginals}
  \end{subfigure}
\end{figure}

\begin{figure}[t]
  \centering
  \supfig{146}{996}{5.2 5.2 5.8 30.1}{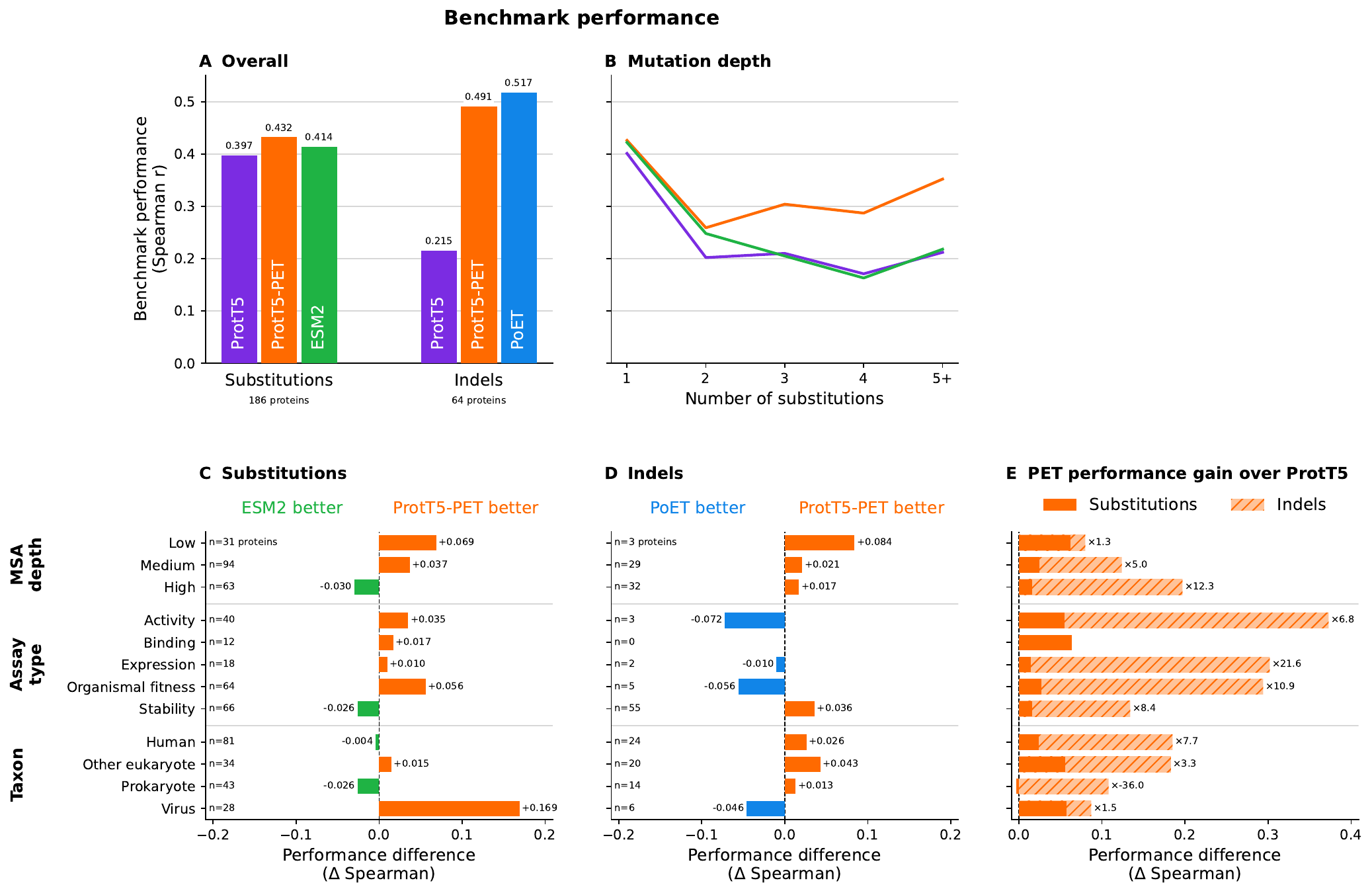}
\caption{\textbf{Stratified benchmark performance of ProtT5-PET against competitive baselines.} Performance is the Spearman correlation across variants between the DMS measurements and model predictions. \textbf{A} Overall performance of substitutions (ProtT5, ProtT5-PET, and ESM2) and indels (ProtT5, ProtT5-PET, and PoET). \textbf{B} Substitution performance by mutation depth. \textbf{C, D} Stratified performance difference between ProtT5-PET and ESM2 for substitutions (C) and ProtT5-PET and PoET for indels (D). Proteins with assays in several categories are counted in each. \textbf{E} Stratified performance change from baseline ProtT5 (step 0) to ProtT5-PET (step 400) for substitutions (solid) and indels (hatched). The number at the end of each bar is the ratio of the indel change to the substitution change.}
  \label{fig:baselines}
\end{figure}

\begin{figure}[t]
  \centering
  \supfig{132}{986}{4.8 10.1 6.0 32.8}{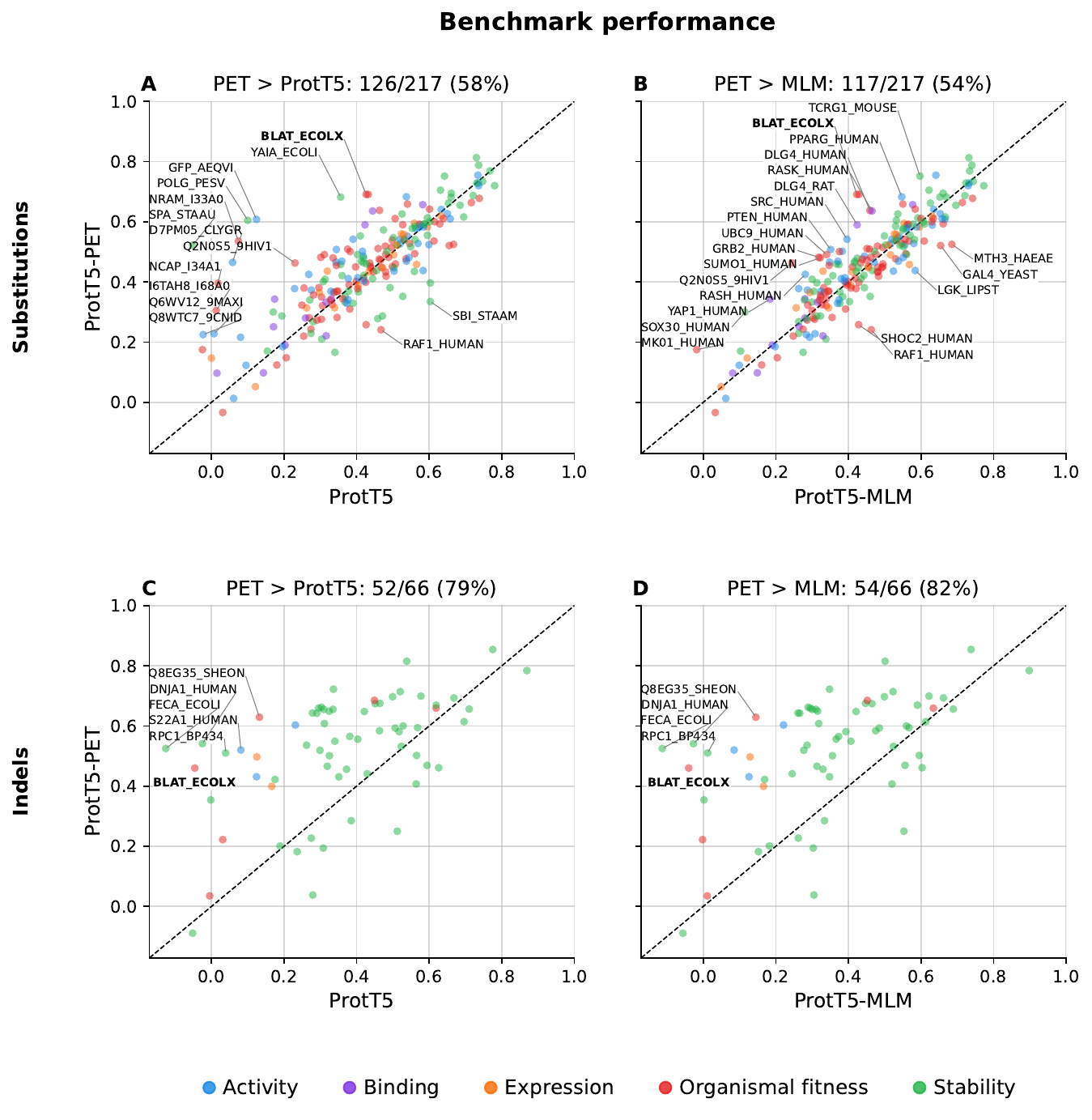}
  \caption{\textbf{Ablation analysis of ProtT5-PET components.} Each point is a DMS assay, plotted by the benchmark performance (Spearman correlation across variants between its measurements and the predictions) of ProtT5-PET ($y$-axis) and of an ablation model ($x$-axis). The ablation model is baseline ProtT5 in the left column and ProtT5 upon MLM evotuning in the right column. The top row shows substitution assays and the bottom row indel assays, colored by assay type. Above each plot is the assay win rate of ProtT5-PET over the ablation. Dashed lines are $x=y$. UniProt IDs are shown for assays whose distance from the diagonal is >1.5 standard deviations over the mean distance. \textit{E. coli} $\beta$-lactamase is consistently among the most improved by PET.}
  \label{fig:ablations_assay_type}
\end{figure}

\begin{landscape}
\thispagestyle{empty}
\AddToHookNext{shipout/foreground}{\put(568.8,-397.5){\makebox(0,0){\rotatebox{90}{\normalfont\normalsize\thepage}}}}
\makeatletter\advance\textheight 1in \advance\vsize 1in \advance\@colht 1in \advance\@colroom 1in\makeatother
\setlength{\figX}{\linewidth}
\begin{figure}[t]
  \centering
  \vspace*{-0.9in}
  \supfig{19}{927}{4.5 5.2 5.7 28.1}{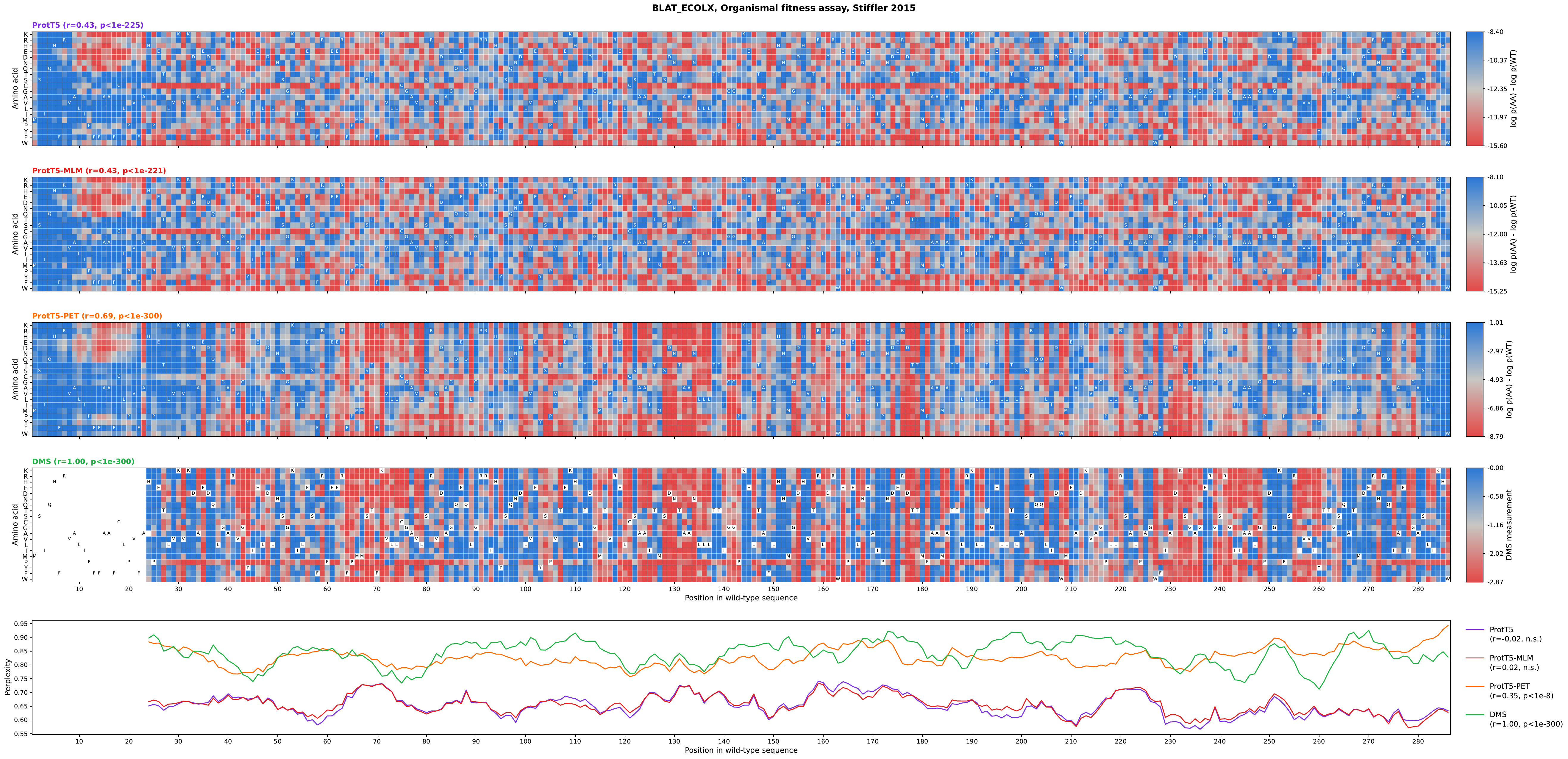}
\caption{\textbf{\textit{Escherichia coli} $\beta$-lactamase scores and perplexity.} The top three heatmaps show single-substitutions masked-marginal scores $\log p(\mathrm{AA}) - \log p(\mathrm{WT})$ of baseline ProtT5 (step 0, purple), ProtT5 upon MLM evotuning (red), and ProtT5-PET (step 400, orange), for each amino acid (AA, rows) at each wild-type position (WT, columns). The fourth heatmap shows the DMS measurements of the organismal fitness assay (\citealp{stiffler2015evolvability}, green), where white cells were not measured. The WT residue is written in its cell. Heatmap colors run from low (red) to high (blue); titles give the Spearman correlation of each model's scores with the DMS. The bottom plot shows the 10-position smoothed perplexity. Perplexity was calculated as the exponentiated entropy of the soft-max standardized scores, divided by the number of measured amino acids. The Spearman correlation between each model's perplexity (before smoothing) and the DMS is shown in the legend along with the $p$-value (n.s. = not significant).}
  \label{fig:blat}
\end{figure}
\end{landscape}

\begin{figure}[t]
  \centering
  \supfig{132}{986}{4.8 10.1 6.0 32.8}{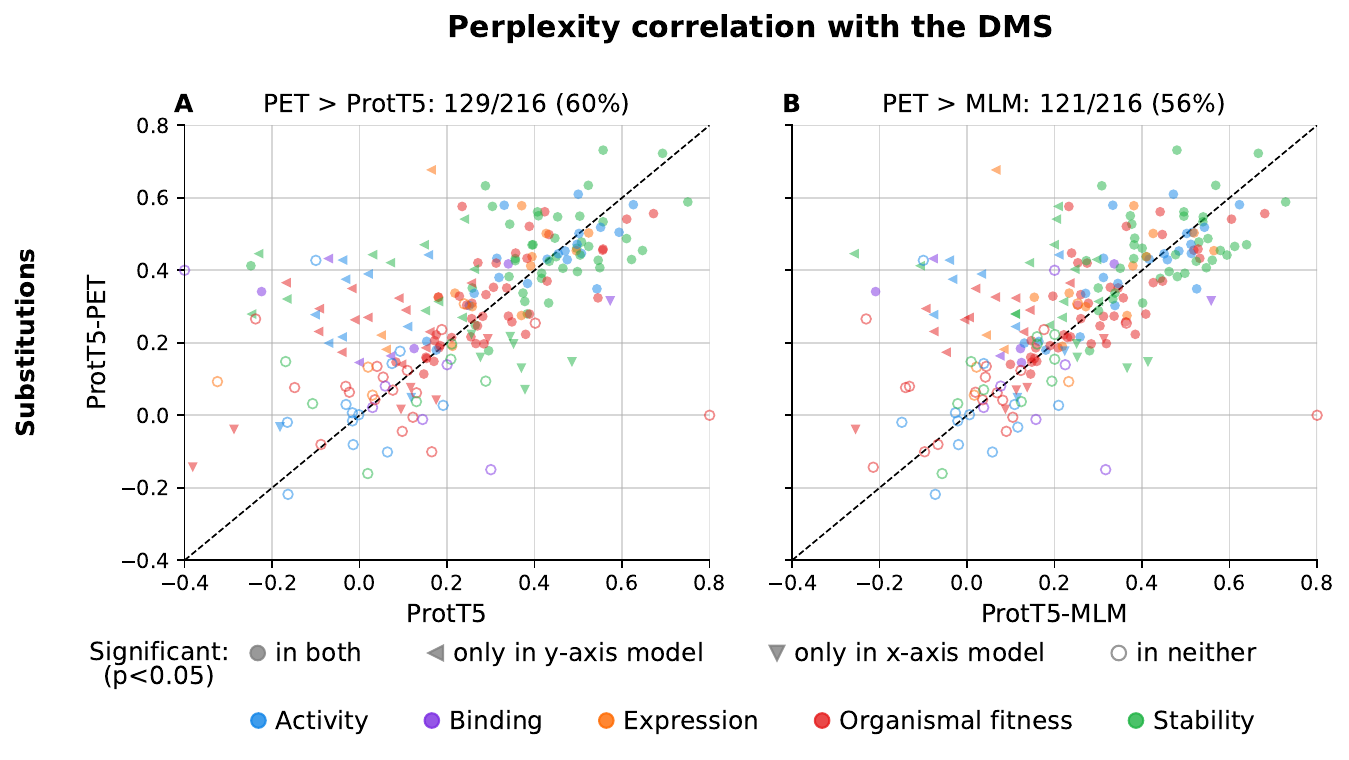}
  \caption{\textbf{DMS perplexity alignment with ProtT5-PET}, defined as in Figure~\ref{fig:blat}. Each point is a substitution DMS assay, plotted by the Spearman correlation of perplexity across positions between the DMS and ProtT5-PET ($y$-axis) or an ablation model ($x$-axis). The ablation model is baseline ProtT5 on the left and ProtT5 upon MLM evotuning on the right. Marker shape indicates significance and color indicates assay type. Above each plot is the assay win rate of ProtT5-PET over the ablation. Dashed lines are $x=y$. One assay with constant DMS perplexity is omitted.}
\label{fig:perplexity_assay_type}
\end{figure}

\end{document}